\documentclass[sigconf, nonacm]{acmart}

\usepackage{pvldb}

\usepackage{enumitem}
\usepackage{algorithm}
\usepackage{algpseudocode}
\floatname{algorithm}{Procedure}
\usepackage{tcolorbox}
\newtcolorbox[auto counter]{observation}[2][]{
    title={#2},
    colback=white,
    colframe=black,
    boxrule=0.5pt,
    arc=0pt,
    fontupper=\small,
    #1
}

\renewcommand\vldbdoi{XX.XX/XXX.XX}
\renewcommand\vldbpages{XXX-XXX}

\renewcommand\vldbavailabilityurl{URL_TO_YOUR_ARTIFACTS} 

\begin{document}

\title{Arena-OM: Agent Harness for Ontology Matching Evaluation}

\author{Zhangcheng Qiang}
\orcid{0000-0001-5977-6506}
\affiliation{
  \institution{Australian National University}
  \city{Canberra}
  \state{ACT}
  \country{Australia}
}
\email{qzc438@gmail.com}

\begin{abstract}
Ontology matching (OM) is a key technique for achieving ontology interoperability. While many OM systems have been developed over the years, OM evaluation has become critical. The variety of OM systems, with different programming languages and customised settings, makes it difficult to conduct fair comparisons. In this paper, we propose Arena-OM, an agentic platform for OM evaluation. Arena-OM adopts harness engineering for large language models (LLMs) and builds an autonomous LLM agent for OM evaluation. The agent uses function calling to access internal datasets and criteria, uses the model context protocol (MCP) to access different types of OM systems, and uses skills to guide the evaluation workflow. Reproducing the results of the Ontology Alignment Evaluation Initiative (OAEI) 2025 campaign demonstrates its effectiveness in automating unified OM evaluation for real-world applications.
\end{abstract}

\maketitle

\vldbtopmatter

\section{Introduction}
\label{sec: introduction}

The prevalence of artificial intelligence (AI) and large language models (LLMs) is ushering in a new era of ontology matching (OM). Evolving from traditional logic-based OM systems, machine-learning (ML)-based and LLM-based OM systems have received significant attention in recent years. While these systems show remarkable advances in performing OM tasks, evaluating these systems becomes a new challenge.

The complexity of ML-based and LLM-based OM systems increases the demand for automatic OM evaluation. Existing evaluation platforms~\cite{wrigley2012semantic,hertling2019melt} require manual effort to adapt to these new systems and often create heavy workloads and steep learning curves. In the Ontology Alignment Evaluation Initiative (OAEI)~\cite{oaei} campaign, the state-of-the-art LLM-based system Agent-OM~\cite{qiang2023agent} reports evaluation failures due to communication issues and configuration complications~\cite{qiang2025oaei}. Several track organisers also raise concerns about the difficulty of reproducing results from ML-based and LLM-based OM systems.

On the other hand, unifying OM evaluation is an urgent requirement for fair comparisons between different types of OM systems. Existing evaluation platforms~\cite{wrigley2012semantic,hertling2019melt} mainly target traditional logic-based OM systems and provide limited support for ML-based and LLM-based systems. While logic-based OM systems are commonly built in Java~\cite{java} to support reasoners, new ML-based and LLM-based systems more often use Python~\cite{python} to support modern ML and LLM fine-tuning libraries. Moreover, ML-based and LLM-based systems involve using ML models and LLMs within the system. ML models vary in performance across hyperparameter settings, while LLMs vary in size and quantisation choices. The evaluation criteria in different OM systems can vary depending on floating-point arithmetic, integer division, rounding, and averaging methods.

In this paper, we propose a new design paradigm for OM evaluation by introducing the agent harness (a.k.a. harness engineering for LLM agents). The LLM agent enables autonomous evaluation with minimal human effort, while harness engineering enables the agent to build a unified OM evaluation pipeline. We implement the agent harness concept on an agentic platform called Arena-OM (Arena for Ontology Matching). Arena-OM is constructed as an LLM agent. The agent harness provides universal access to internal and external resources. Datasets and evaluation criteria are stored as internal resources, while different OM systems are treated as external resources. This novel architecture enables an automated evaluation pipeline that unifies various types of  OM systems. Specifically, our main contributions include:

\begin{itemize}[wide, noitemsep, topsep=0pt, labelindent=0pt]
\item We introduce the agent harness for OM evaluation. This new paradigm advances the development of an automated and unified OM evaluation pipeline.
\item We propose Arena-OM, a novel agentic platform for OM evaluation. Arena-OM is built with an LLM agent and harness engineering.
\begin{itemize}[wide, noitemsep, topsep=0pt, labelindent=0pt]
\item Arena-OM itself is an autonomous LLM agent.
\item Arena-OM accesses datasets and criteria via function calling.
\item Arena-OM accesses OM systems via model context protocol.
\item Arena-OM learns the evaluation workflow via skills.
\end{itemize}
\item We evaluate Arena-OM in a real-world application to reproduce the results of the OAEI campaign 2025. Arena-OM demonstrates its effectiveness by performing the OM evaluation with minimal difference from human evaluation.
\end{itemize}

The rest of the paper is organised as follows. Section~\ref{sec: related-work} reviews the related work. Section~\ref{sec: system-design} presents the system design. Sections~\ref{sec: system-implementation} and~\ref{sec: system-demonstration} describe the system implementation and demonstration. Section~\ref{sec: system-evaluation} evaluates the system, and Section~\ref{sec: discussion} discusses the implications. Section~\ref{sec: conclusion} concludes the paper.

\section{Related Work}
\label{sec: related-work}

An agent harness aims to scaffold a software infrastructure that wraps around LLMs at runtime to extend their capabilities. Its core components comprise function calling, model context protocol (MCP), and skills. An iconic example is Claude Code~\cite{claudecode}, which can be considered a coding LLM agent with harness engineering. Currently, Claude Code's many internal built-in tools (e.g. code review tools) are invoked by function calling. For third-party services (e.g. GitHub~\cite{github}), Claude Code uses MCP to access these external resources. Communities also develop a wide range of skills to help Claude Code understand domain-specific problems. For example, the frontend design skill~\cite{frontenddesign} enhances Claude Code's web user interface design capabilities by grounding design principles, processes, and constraints.

However, each of these harness components has limitations. Function calling is simple and fast, but is not suitable for complex tasks. MCP provides a standardised interface for accessing different types of resources, but incurs high token costs. Skills describe a high-level workflow for agents, but do not provide detailed implementation. The use of these harness components needs to be carefully considered in real-world applications.

\section{System Design}
\label{sec: system-design}

\begin{figure}[htbp]
\centering
\includegraphics[width=0.6\linewidth]{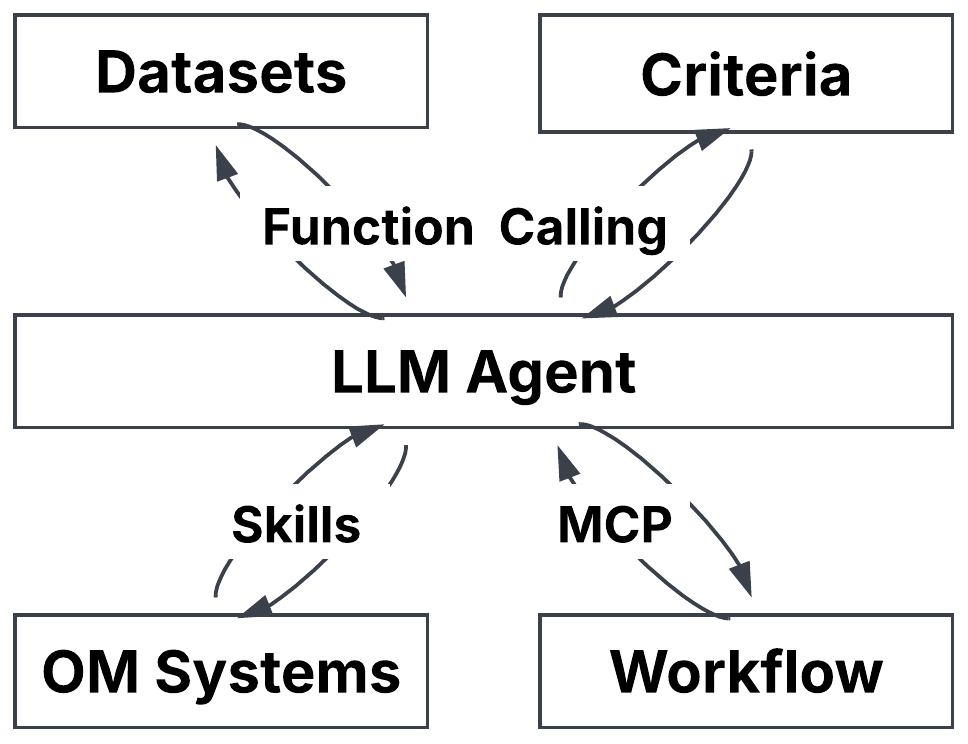}
\caption{System design of Arena-OM.}
\Description{System design of Arena-OM.}
\label{fig: arena-design}
\end{figure}

Arena-OM follows the single source of truth (SSOT) design principle. SSOT means each piece of information has only one source, commonly used in data integration and data warehousing to avoid data redundancy. From a system perspective, this means each piece of knowledge has a single and unambiguous representation within the system (a.k.a. the DRY principle, Don't Repeat Yourself). Arena-OM aims to provide universal datasets and criteria and use unique access points for each OM system. Figure~\ref{fig: arena-design} shows the system design of Arena-OM.

\begin{itemize}[wide, noitemsep, topsep=0pt, labelindent=0pt]

\item Arena-OM is an autonomous LLM agent. As an agent, Arena-OM has planning and memory modules. It can plan a complicated OM evaluation workflow step by step, store the conversation in the cache as short-term memory, and save the evaluation results in the database as long-term memory.

\item Arena-OM accesses datasets and criteria via function calling. The datasets and criteria are relatively stable in OM evaluation. To ensure unique access, data and criteria are stored within Arena-OM. Any OM system that uses Arena-OM for evaluation is required to use its built-in datasets and criteria.

\item Arena-OM accesses OM systems via MCP. OM systems vary by programming language and customised settings. OM systems can also update their intent and change these settings. Therefore, it is not possible to develop a function calling for an OM system with stable input and output variables. Instead, MCP, which is language-agnostic and provides standard communication protocols, is better suited for this scenario. MCP defines only the communication protocol, allowing OM systems to be updated internally without changing communication rules.

\item Arena-OM learns the evaluation workflow via skills. LLMs may know the OM evaluation workflow, but this knowledge may be incomplete. Distilling this skill from existing OM systems provides an up-to-date guideline for the evaluation workflow.

Here, we consider internal resources as those provided by the Arena-OM, while external resources are those provided by third parties. Therefore, datasets, criteria, and workflow are internal resources, while OM systems are external resources. We use Docker containers and images to separate the internal and external resources. Figure~\ref{fig: arena-architecture} shows the architecture of Arena-OM. Arena-OM is maintained in a Docker container, allowing users to build, deploy, and update multiple Docker images. The LLM agent, workflow, and internal resources (i.e. datasets and criteria) are maintained in one Docker image. Each external resource (i.e. the OM system) is maintained in a separate Docker image.

\begin{figure}[htbp]
\centering
\includegraphics[width=1\linewidth]{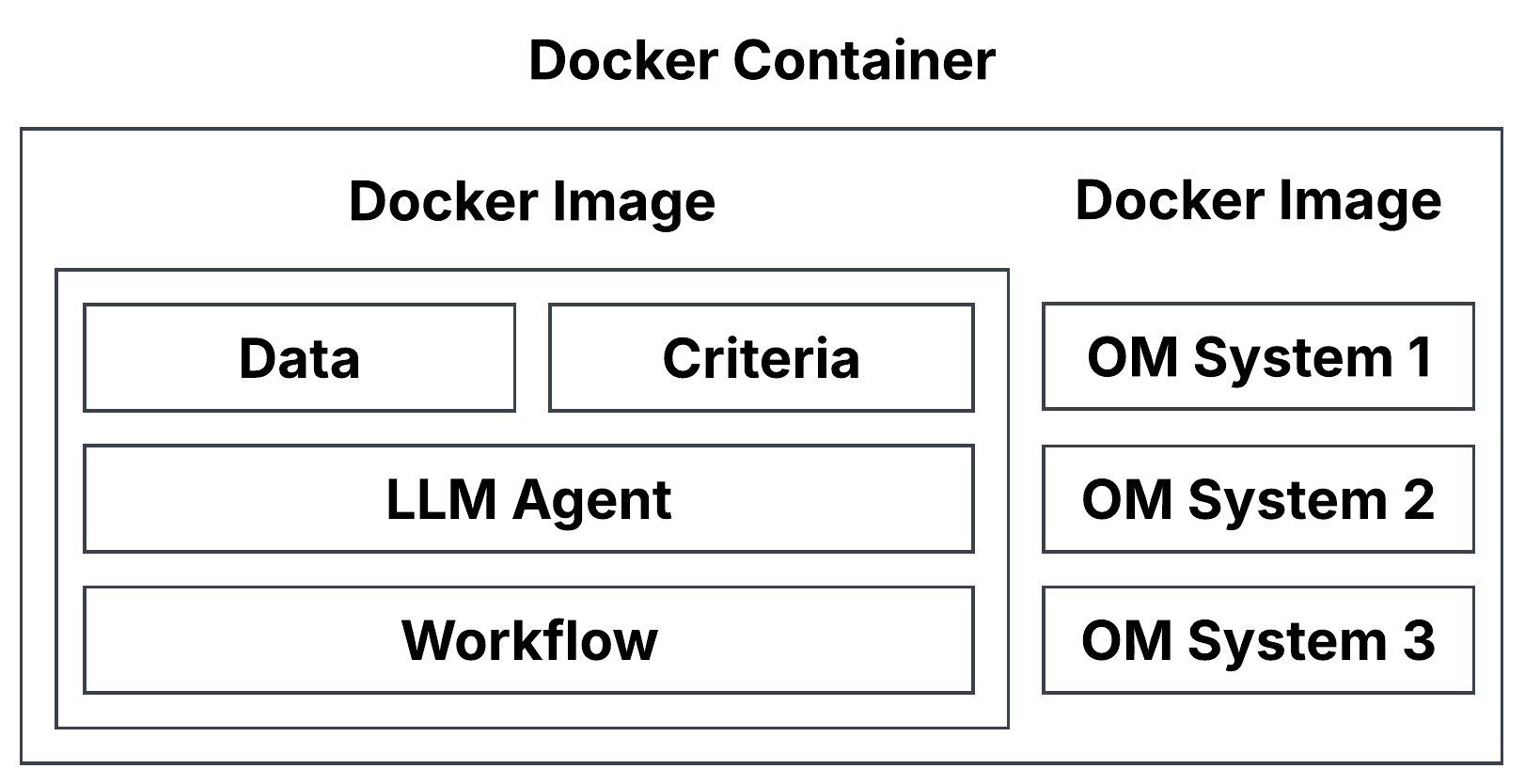}
\caption{Architecture of Arena-OM.}
\Description{Architecture of Arena-OM.}
\label{fig: arena-architecture}
\end{figure}

\end{itemize}

\section{System Implementation}
\label{sec: system-implementation}

We use the Agent Development Kit (ADK)~\cite{adk} to build the LLM agent. Commercial API-accessed LLMs are accessed directly via API keys, while open-source LLMs are served in Ollama~\cite{ollama}. A PostgreSQL~\cite{postgresql} database stores the evaluation results, as part of the agent memory.

\subsection{Datasets and Criteria}

Datasets have two categories: traditional datasets and ML/LLM datasets. Traditional datasets include the full set, while ML/LLM datasets separate the training alignment from the test alignment. We add a version tag to control the dataset version. Note that OM systems using ML/LLM datasets do not require a training or fine-tuning procedure. OM systems are allowed to directly run the testing subset without using the training subset. Different criteria apply to these two dataset categories.

\begin{itemize}[wide, noitemsep, topsep=0pt, labelindent=0pt]

\item Traditional datasets: A traditional dataset contains a source ontology, a target ontology, and their reference alignment. Evaluation criteria include precision, recall, and F1 score.

\item ML/LLM datasets: An ML/LLM dataset contains a source ontology, a target ontology, one subset for training or fine-tuning,  and one subset for testing. Each subset has a separate reference alignment. Evaluation criteria include precision, recall, and F1 score, as well as hit@k and MRR.

\end{itemize}

Arena-OM accesses datasets and criteria via function calling. Procedure~\ref{alg: agent-evaluation} shows an example of using function calling for a classic OM evaluation. The LLM agent invokes the evaluation function by passing the dataset and system name, and the function returns the precision, recall, and F1 score.

\begin{algorithm}
\caption{Evaluation by agent function calling}
\label{alg: agent-evaluation}
\begin{algorithmic}
\Require user request $q$; OM system $S$; dataset $D = (O_s, O_t, R)$
\Ensure $\mathit{Precision}$, $\mathit{Recall}$, $\mathit{F1\ Score}$

\Procedure{Agent}{$q$}
    \State $A \gets$ \Call{MatchDataset}{$S, D$}
    \State $(\mathit{Precision}, \mathit{Recall}, \mathit{F1\ Score}) \gets$ \Call{EvaluateAlignment}{$A, R$} 
    \State \Return answer to $q$ reporting $\mathit{Precision}, \mathit{Recall}, \mathit{F1\ Score}$
\EndProcedure

\Statex
\Function{MatchDataset}{$S, D$}
    \State $A \gets S.\textsc{match}(O_s, O_t)$
    \State \Return $A$
\EndFunction

\Statex
\Function{EvaluateAlignment}{$A, R$}
    \State $TP \gets |A \cap R|$; \quad $FP \gets |A \setminus R|$; \quad $FN \gets |R \setminus A|$
    \State $\mathit{Precision} \gets \dfrac{TP}{TP + FP}$; \quad $\mathit{Recall} \gets \dfrac{TP}{TP + FN}$
    \State $\mathit{F1\ Score} \gets \dfrac{2 \cdot \mathit{Precision} \cdot \mathit{Recall}}{\mathit{Precision} + \mathit{Recall}}$
    \State \Return $\mathit{Precision}, \mathit{Recall}, \mathit{F1\ Score}$
\EndFunction

\end{algorithmic}
\end{algorithm}

\subsection{OM Systems}

\begin{figure}[htbp]
\centering
\includegraphics[width=1\linewidth]{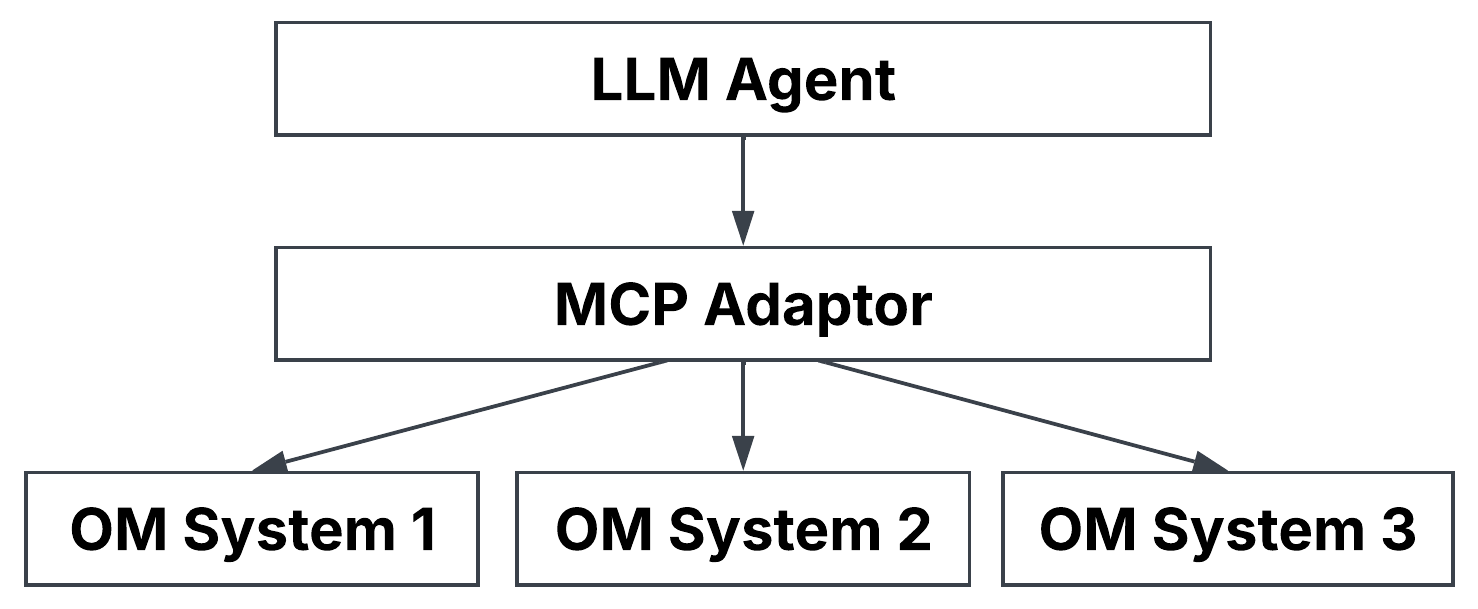}
\caption{MCP architecture of Arena-OM.}
\Description{MCP architecture of Arena-OM.}
\label{fig: arena-MCP}
\end{figure}

Arena-OM accesses OM systems via MCP. Figure~\ref{fig: arena-MCP} shows the MCP architecture of Arena-OM. The MCP service follows the client–server model. Each OM system is constructed as an MCP server, and Arena-OM is the MCP client. To tackle the diversity of different OM systems, we also build a universal MCP adapter as a middleware interface to standardise the protocol contract. We use Claude Code to build an MCP adapter. The main rule is to minimise changes and add only an MCP layer to preserve the originality.

Procedure~\ref{alg: mcp} shows the MCP procedure for an OM task. The MCP client (i.e. Arena-OM) sends the request with the dataset name and file paths to the MCP server (i.e. the OM system). Note that the traditional dataset sends the paths of the source and target ontologies, while the ML/LLM dataset also sends the training alignment path. The reference alignment (or test alignment path in the ML/LLM datasets) is never sent to the OM system. If the OM system requires a reference alignment to compile, the MCP adapter generates an empty reference alignment. The OM system returns the system alignment. Arena-OM uses the reference alignment and built-in criteria to evaluate the results.

\begin{algorithm}[htbp]
\caption{MCP procedure for an ontology matching task}
\label{alg: mcp}
\begin{algorithmic}

\Procedure{Client}{$d, s, T$}
    \Statex \textbf{Input:} dataset $d$, OM system $s$,
    \Statex \hspace{3em} training alignment $T$ (optional)
    \Statex \textbf{Output:} evaluation result $R$
    \State $F \gets \{d.\mathit{source}, d.\mathit{target}\}$
    \If{$T$ is given}
        \State $F \gets F \cup \{T\}$
    \EndIf
    \State $k \gets \Call{GrantKey}{F}$
    \State $A \gets \Call{Server}{d.\mathit{name}, F, k}$
    \State \Call{RevokeKey}{$k$}
    \If{$T$ is given}
        \State $A \gets A \setminus T$
    \EndIf
    \State $R \gets \Call{Evaluate}{A, d.\mathit{reference}}$
    \State \Return $R$
\EndProcedure

\Statex
\Procedure{Server}{$n, F, k$}
    \Statex \textbf{Input:} dataset name $n$, file paths $F$, key $k$
    \Statex \textbf{Output:} alignment $A$
    \State $D \gets \texttt{data}/n$
    \If{$D$ exists}
        \State delete $D$
    \EndIf
    \State download $F$ into $D$ with key $k$
    \State $A \gets \Call{Adapter}{D.\mathit{source}, D.\mathit{target}, D.\mathit{train}}$
    \State \Return $A$
\EndProcedure

\Statex
\Procedure{Adapter}{$S, G, T$}
    \Statex \textbf{Input:} source ontology $S$, target ontology $G$,
    \Statex \hspace{3em} training alignment $T$ (optional)
    \Statex \textbf{Output:} alignment $A$
    \State $C \gets$ configuration of $s$ for $S$ and $G$
    \If{$T$ is given}
        \State $C \gets C$ with $T$ as known mappings
    \EndIf
    \State $A \gets$ run $s$ with $C$
    \State \Return $A$
\EndProcedure

\end{algorithmic}
\end{algorithm}

\subsection{Workflow}

The evaluation workflow is guided by skills. We use Skill Seekers~\cite{skillseekers} to summarise the evaluation workflow for three state-of-the-art OM systems: the logic-based system LogMap~\cite{jimenez2011logmap1,jimenez2011logmap2}, the ML-based system BERTMap~\cite{he2022bertmap}, and the LLM-based system Agent-OM. We implement Skill Seekers as a built-in MCP service in Arena-OM. Textbox~\ref{box: mcp} shows the distilled skill for the evaluation workflow.

\begin{observation}[label={box: mcp}]{Evaluation Workflow (AI-generated content)}
1. \textbf{Prepare the task.} Fix the ontology files, reference and versions, and record checksums. Decide which entity kinds are in scope.\\
2. \textbf{Write the protocol before running anything.} Fix the relation rule, uncertain-mapping rule, threshold rule, data split, scored pipeline stage and number of runs.\\
3. \textbf{Prepare inputs.} Give systems the same information where possible. Record every system-specific step, such as adding synonyms to labels.\\
4. \textbf{Isolate the reference.} Matching must not read test mappings. Check the files and code paths each run uses.\\
5. \textbf{Run each system} in a clean output location. Record commit, settings, models, seeds, hardware, time and cost.\\
6. \textbf{Locate the final alignment.} Do not score candidates, anchors, pre-repair sets or metric files.\\
7. \textbf{Normalise.} Convert every output to the same representation: full IRIs, source-to-target direction, common relation symbols, duplicates removed.\\
8. \textbf{Score all systems with one scorer}, not with each system's own evaluator. None of the supplied documents provides a shared scorer, so implement the procedure below and test it on a small hand-checked case.\\
9. \textbf{Summarise repeated runs} and check the results: inspect false positives and negatives, and check coherence of the merged ontologies with a reasoner \textbf{(general)}.\\
10. \textbf{Compare and report} the metrics together with supervision, inputs, rules, exclusions, failures and cost.
\end{observation}

\section{System Demonstration}
\label{sec: system-demonstration}

The Arena-OM online platform has six main functionalities: Leaderboard, Evaluation, Datasets, Systems, Criteria, and Users.

\begin{itemize}[wide, noitemsep, topsep=0pt, labelindent=0pt]

\item Leaderboard: The leaderboard lists the performances of OM systems on different datasets. Arena-OM allows OM systems to run on the datasets with different settings, and the leaderboard selects the best performance. The leaderboard provides an ``All Configurations'' option to list the full experiments, with mean and standard deviation provided for further investigation.

\item Evaluation: Evaluation allows users to select a dataset, choose one or more OM systems, run the evaluation, and view the results. For LLM-based systems, we also allow users to select commercial API-accessed models or open-source models.

\item Datasets: Datasets allow users to view existing datasets or upload a new dataset. We provide the number of source ontology entities, target ontology entities, and reference mappings. Users can also see a few samples of these to get a general view of the dataset. For uploading a new dataset, users need to fill in several metadata fields, such as dataset type and target domain.

\item Systems: Systems allow users to view existing OM systems or upload a new OM system. Currently, we provide one built-in system called Lexical Basenine, which performs the OM task purely by matching entity label names. We also input three state-of-the-art OM systems via MCP: LogMap, BERTMap, and Agent-OM, which cover different types of OM systems. For uploading a new OM system, users need to provide a public GitHub link (or a private GitHub link with authentication keys) and confirm the system settings. The agent then builds an MCP adapter to link the system to the platform and invokes a smoke test. Users can register the system only if the system passes the smoke test. For OM systems that fail the smoke test, the platform also provides explanations for further investigation.

\item Criteria: Criteria record the evaluation criteria used in the platform. They also record several platform rules, such as the leaderboard ranking policy for tie-breaking results.

\item Users: Users are only available to the system administrator. This function allows the administrator to view current users and add new ones. There are two types of system users. Organisers can add new datasets to the platform, while participants can register new OM systems for evaluation.

\end{itemize}

\begin{figure}[htbp]
\centering
\includegraphics[width=1\linewidth]{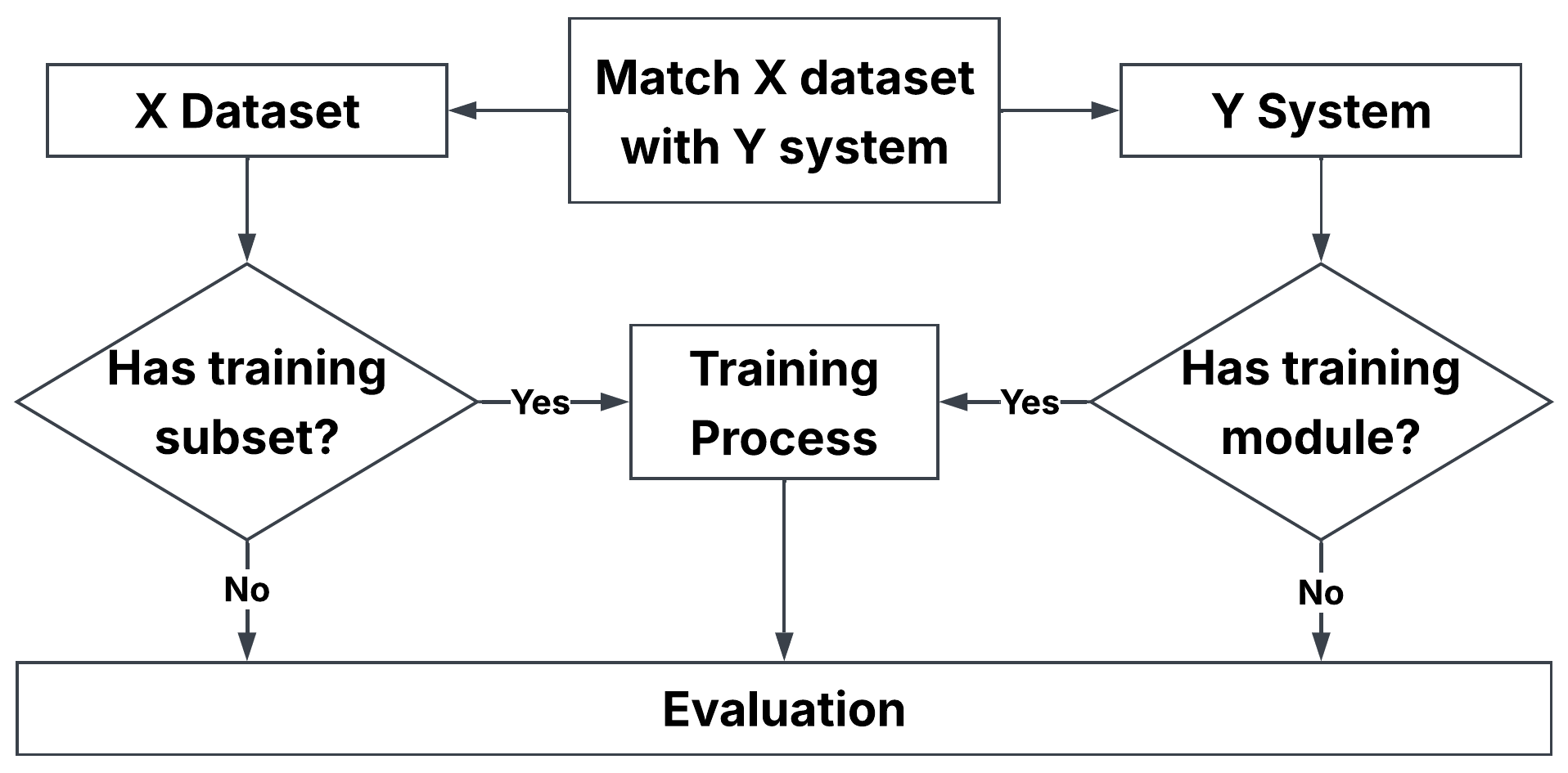}
\caption{Flow of the Arena-OM chatbox.}
\Description{Flow of the Arena-OM chatbox.}
\label{fig: arena-flow}
\end{figure}

A chatbox allows users to operate the platform using stateless text. For example, if the user wants to use Agent-OM to perform the mouse-human dataset, typing "Match mouse-human dataset with Agent-OM" is equivalent to selecting the mouse-human dataset and the Agent-OM system in the Evaluation tab. Figure~\ref{fig: arena-flow} shows the flow chart for performing a general OM evaluation task in the Arena-OM chatbox. For the matching task with the X dataset and the Y system, the chatbox automatically detects their types and decides whether a training process is required before the evaluation.

\section{System Evaluation}
\label{sec: system-evaluation}

In this section, we use Arena-OM to reproduce the results of the OAEI 2025 campaign. We expect Arena-OM, running as an autonomous agent, to achieve results close to those manually evaluated by track organisers.

\subsection{Evaluation Criteria}

To assess the difference between Arena-OM evaluation and human evaluation, we use three metrics: mean absolute difference (MAD), Chebyshev distance (CD), and Jaccard distance (JD). We exclude the F1 score and use only precision and recall for these metrics because the F1 score is derived from precision and recall.

\begin{itemize}[wide, noitemsep, topsep=0pt, labelindent=0pt]

\item MAD measures the average magnitude of changes, while CD measures the largest difference from the system performance level. Given Arena-OM precision $P_1$ and recall $R_1$ and original system precision $P_2$ and recall $R_2$, MAD and CD are defined as:

\begin{equation}
\mathrm{MAD} = \frac{|P_1-P_2|+|R_1-R_2|}{2}
\label{eq: mad}
\end{equation}

\begin{equation}
\mathrm{CD} = \max\left(|P_1-P_2|, |R_1-R_2|\right)
\label{eq: cd}
\end{equation}

\item JD measures the difference from the system alignment level. Given Arena-OM alignment $A_1$ and original system alignment $A_2$, JD is defined as:

\begin{equation}
JD(A_1,A_2) =
1-\frac{|A_1\cap A_2|}{|A_1\cup A_2|}
\label{eq: jd}
\end{equation}

\end{itemize}

\subsection{Reproducing Anatomy Track}

The anatomy track includes eleven OM systems in the OAEI 2025 campaign. These systems are of various types. The results show that MAD is below 0.01 and CD is below 0.02.

\subsection{Reproducing Agent-OM Results}

Agent-OM participated in eight tracks in the OAEI 2025 campaign and five were fully evaluated. We use Arena-OM to reproduce these tracks across 42 datasets. The results show that JD is below 0.05.

\section{Discussion}
\label{sec: discussion}

\begin{itemize}[wide, noitemsep, topsep=0pt, labelindent=0pt]

\item There is no universal naming standard for terms used in OM systems. For example, OM systems use similarity, similarity thresholds, and cut-off points differently. We interpret similarity as the similarity between two different entities, while the similarity threshold is the cut-off point used to consider a valid mapping. Cut-off points have the same meaning as similarity thresholds for mapping, but sometimes also mean the minimum confidence for each mapping. We call for community action on this and suggest OM systems use a model card~\cite{mitchell2019model} to specify hyperparameter settings for reproducibility.

\item There is a need to separate the evaluation of different types of systems. For example, LLM-based systems leverage LLMs and often perform better than traditional logic-based systems, but this does not mean logic-based systems are useless. These systems are useful in resource-constrained environments and should be compared with systems built for the same purposes.

\item It is unclear whether part of the reference alignment can be used to train or fine-tune OM systems. We include such ML/LLM datasets in Arena-OM, but training on these datasets may cause considerable knowledge leakage. It would be more appropriate to evaluate the performance of trained or fine-tuned OM systems in different domains and datasets.

\end{itemize}

\section{Conclusion}
\label{sec: conclusion}

In this paper, we introduce the agent harness for OM evaluation and propose a new agentic platform called Arena-OM. Arena-OM features an LLM agent that automates the OM workflow and utilises harness engineering (e.g. function calling, MCP, and skills) to unify the evaluation pipeline. Arena-OM achieved results close to human evaluation in the OAEI 2025 campaign.

We use MCP to connect OM systems. For advanced agent-based OM systems, MCP can be upgraded to the Agent2Agent (A2A) protocol. We distil a skill for the OM evaluation workflow. This approach can be extended to broader OM tasks. Arena-OM contributes to the agentic OM workflow, consisting of Agent-OM, Crowd-OM~\cite{qiang2026crowdsourcing}, and Arena-OM. We aim for a fully automated and unified workflow for OM deployment, validation, and evaluation.

\begin{acks}
The author thanks the Commonwealth Scientific and Industrial Research Organisation (CSIRO) for supporting this project. The author acknowledges the discussions at the 21st International Workshop on Ontology Matching (OM 2026) collocated with the 25th International Semantic Web Conference (ISWC 2026). Arena-OM's design system is derived from the Australian National University (ANU) web style guide available at \url{https://webpublishing.anu.edu.au/web-style-guide}.
\end{acks}

\bibliographystyle{ACM-Reference-Format}
\bibliography{qiang-bibliography-vldb}

\end{document}